\documentclass[11pt]{article}

\usepackage[table]{xcolor}
\usepackage[preprint]{acl}
\usepackage{times}

\usepackage{iftex}
\ifPDFTeX
\usepackage[utf8]{inputenc}
\usepackage[T1]{fontenc}
\else
\usepackage{xeCJK}
\setCJKsansfont{Noto Sans CJK SC}
\fi
\usepackage{amsmath,amssymb,amsthm}
\usepackage{bm}
\usepackage{graphicx}
\usepackage{booktabs}
\usepackage{multirow}
\definecolor{tabavg}{RGB}{232,239,247}
\definecolor{takeawayhead}{RGB}{215,226,240}
\usepackage{microtype}
\usepackage{caption}
\usepackage{needspace}
\usepackage{enumitem}
\usepackage{placeins}
\usepackage{natbib}
\hypersetup{colorlinks=true,linkcolor=blue!60!black,citecolor=teal!70!black,
            urlcolor=blue!50!black,
            pdftitle={Not All Teachers Are Reachable: A Statistical Manifold View of On-Policy Distillation},
            pdfauthor={Mohan Jing, Yue Yang, Kaili Zhang, Bo Tang, Tao Liu, Weiqing Li}}

\newcommand{\pS}{\pi_{\mathrm{S}}}
\newcommand{\pRL}{\pi^{*}_{\mathrm{S}}}
\newcommand{\pT}{\pi_{\mathrm{T}}}
\newcommand{\pth}{\pi_{\theta}}
\newcommand{\pproj}{\pi^{\mathrm{proj}}_{\mathrm{T}}}
\newcommand{\pL}{\pi_{\lambda}}
\newcommand{\KL}{D_{\mathrm{KL}}}
\newcommand{\E}{\mathbb{E}}

\newcommand{\takeaway}[1]{%
  \par\vspace{5pt plus 1pt minus 2pt}%
  \begingroup
  \setlength{\fboxsep}{3pt}%
  \noindent\vbox{%
    \offinterlineskip
    \hbox{\colorbox{takeawayhead}{%
      \makebox[\dimexpr\linewidth-2\fboxsep\relax][l]{\textbf{Takeaway}}}}%
    \hbox{\colorbox{tabavg!85}{%
      \parbox{\dimexpr\linewidth-2\fboxsep\relax}{#1}}}%
  }\par
  \endgroup\vspace{1pt plus 1pt minus 1pt}%
}

\theoremstyle{plain}
\newtheorem{proposition}{Proposition}

\title{Not All Teachers Are Reachable:\\A Statistical Manifold View of On-Policy Distillation}

\author{%
  \begingroup
  \hypersetup{urlcolor=black}%
  \begin{tabular}{@{}ccc@{}}
    \textbf{Mohan Jing} & \textbf{Yue Yang} & \textbf{Kaili Zhang} \\
    {\small\normalfont\texttt{\href{mailto:jing.mohan@zte.com.cn}{jing.mohan@zte.com.cn}}} & {\small\normalfont\texttt{\href{mailto:yang.yue9@zte.com.cn}{yang.yue9@zte.com.cn}}} & {\small\normalfont\texttt{\href{mailto:zhang.kaili@zte.com.cn}{zhang.kaili@zte.com.cn}}} \\[0.55em]
    \textbf{Bo Tang} & \textbf{Tao Liu} & \textbf{Weiqing Li} \\
    {\small\normalfont\texttt{\href{mailto:tang.bo@zte.com.cn}{tang.bo@zte.com.cn}}} & {\small\normalfont\texttt{\href{mailto:liu.tao23@zte.com.cn}{liu.tao23@zte.com.cn}}} & {\small\normalfont\texttt{\href{mailto:li.weiqing5@zte.com.cn}{li.weiqing5@zte.com.cn}}}
  \end{tabular}%
  \endgroup\\\noalign{\vskip 7pt}
  {\normalsize\normalfont ZTE Corporation}
}

\begin{document}
\maketitle

\begin{abstract}
On-policy distillation (OPD) offers a compute-efficient method for transferring capabilities from reinforcement learning (RL) teachers. However, it remains unclear whether a student can represent its teacher's output distributions. From a statistical manifold perspective, a teacher is unreachable when its output distributions lie off the student's manifold, which is the set of distributions the student architecture can represent. The same-architecture RL teacher is reachable by construction, and larger same-family teachers are harder to fit. Distilled from its own RL model, Qwen3-1.7B reaches a final top-16 overlap ratio of 0.9816 and a KL divergence of 0.0016. With Qwen3-4B-RL and Qwen3-8B-RL as teachers, its overlap ratio plateaus near 0.75, with final KL of 0.2907 and 0.1665, respectively. Normalized geometric mixtures of pre-RL and RL output distributions remain close to the student's manifold. Across five mixture weights from 0.8 to 1.2, Qwen3-1.7B/4B/8B fit their respective geometric mixture targets with final overlap ratios above 0.94 and KL below 0.01. In multi-teacher OPD, domain-routed distillation yields a closer fit to each domain's RL teacher than unrouted distillation from mixtures of the teachers' output distributions, achieving a mean final overlap ratio of 0.9759 and a mean KL of 0.0036 across math and code.
The code is available on \href{https://github.com/Jmh0527/Not-All-Teachers-Are-Reachable}{GitHub}.
\end{abstract}

\section{Introduction}\label{sec:intro}

\begin{figure*}[t]
\centering
\includegraphics[width=\linewidth]{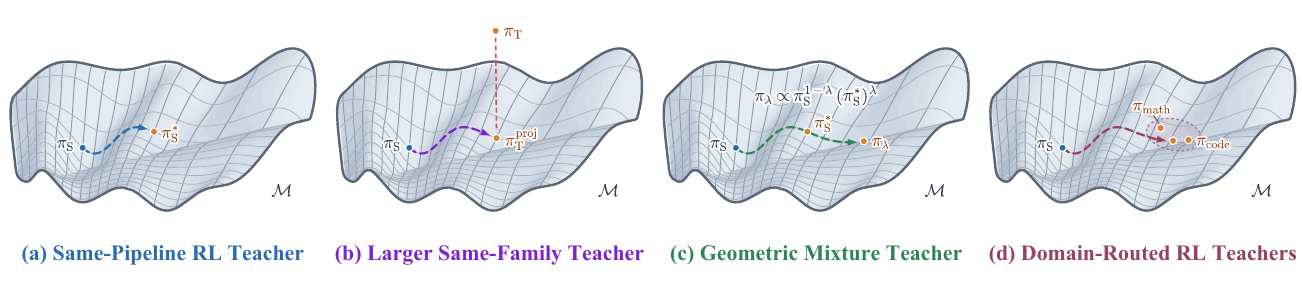}
\caption{Teacher reachability in OPD. $\mathcal{M}$ denotes the student's statistical manifold. The arrows trace the student's optimization path from the pre-RL distribution $\pS$. \textbf{(a)} The same-pipeline RL teacher $\pRL$ lies on $\mathcal{M}$. \textbf{(b)} The larger same-family teacher $\pT$ typically lies off $\mathcal{M}$. Its projection $\pproj$ gives the best attainable fit. \textbf{(c)} The geometric mixture teacher $\pL$, which combines $\pS$ and $\pRL$ with weight $\lambda$, remains close to $\mathcal{M}$. \textbf{(d)} Domain routing brings the student into a shared neighborhood of the RL teachers $\pi_{\mathrm{math}}$ and $\pi_{\mathrm{code}}$.}
\label{fig:motivation}
\end{figure*}

On-policy distillation (OPD) has become a popular component of post-training, adopted in the pipelines of recent reasoning models~\citep{rethinkingOPD2026,mimov2_2026}. In OPD the student generates its own trajectories, and the teacher supplies next-token distributions at every prefix the student generates~\citep{gkd2023,minillm2023}. Given a trained teacher, OPD provides dense token-level supervision and can achieve reasoning performance comparable to that of direct reinforcement learning (RL) with less additional training compute~\citep{tmlOPD2025,rethinkingOPD2026}.

The choice of teacher shapes what the student can learn from this supervision. Two common choices are an RL teacher trained from the student's initial checkpoint~\citep{tmlOPD2025} and a larger teacher from the same model family~\citep{qwen3_2025}. For a given student, a higher-scoring teacher can yield no gain, whereas a lower-scoring teacher can improve performance~\citep{rethinkingOPD2026}. Even when two teachers achieve comparable benchmark scores, distillation from the smaller teacher may yield better student performance~\citep{scalingOPD2026}. These findings motivate studying whether a given student can represent a teacher's output distributions and how closely it can fit them through OPD.

The student's model capacity limits which teacher output distributions it can represent. Model capacity is determined by the architecture: more refined designs and larger model sizes yield greater model capacity. From the perspective of information geometry, the output distributions a model can produce constitute a statistical manifold whose coordinates are the model parameters~\citep{amari2000}, so a higher-capacity model spans a larger manifold. Training updates a model's parameters and thereby moves its output distribution along the manifold it spans. The student cannot exactly represent teacher output distributions that lie off its manifold.

The same-pipeline RL model shares the student's architecture, so its output distribution $\pRL$ lies on $\mathcal{M}$ and is reachable (Figure~\ref{fig:motivation}(a)). For the larger same-family teacher, the teacher's output distribution $\pT$ typically lies off $\mathcal{M}$ and is unreachable. The best fit under OPD is its projection $\pproj$ onto $\mathcal{M}$ (Figure~\ref{fig:motivation}(b)). Consequently, the quality of the projected target cannot be reliably inferred from the teacher's performance alone, rendering the gains of OPD uncertain and prone to diminishing in practice~\citep{scalingOPD2026,dopd2026}. With Qwen3-1.7B as the student, final overlap ratio reaches $0.9816$ and KL falls to $0.0016$ with the same-pipeline RL teacher, compared with overlap ratio near $0.75$ and KL of $0.1665$--$0.2907$ with the two larger same-family teachers.

% We replace the single-model teacher with a geometric interpolation of the output distributions of the pipeline's pre-RL model and its RL model, defined by combining the two log-probabilities. The two models share one architecture, so their output distributions lie on the same statistical manifold. The geometric interpolation follows the e-geodesic between these endpoints. At each prefix, we bound its distance to the student manifold in terms of the endpoint KL and the local geometry of the manifold. The bound also covers a short extrapolation within the same neighborhood (Figure~\ref{fig:motivation}(c)). Because the extrapolated target outperforms the RL model, OPD can pull the student past the RL model, whereas an off-manifold teacher only allows the student to converge to its projection.
We find that the normalized geometric mixture $\pL$ of the pre-RL distribution $\pS$ and the same-pipeline RL distribution $\pRL$ remains close to $\mathcal{M}$ (Figure~\ref{fig:motivation}(c)). Across three Qwen3 model sizes and five mixture weights, the distilled students closely fit their respective geometric mixture teachers, with final overlap ratio of $0.9612$--$0.9829$ and KL of $0.0013$--$0.0034$.

We further study teacher reachability in multi-teacher OPD (MOPD)~\citep{maMOPD2026} with the math and code RL teachers $\pi_{\mathrm{math}}$ and $\pi_{\mathrm{code}}$. We compare domain-routed MOPD with unrouted variants that use equal-weight geometric or arithmetic mixtures of the teacher distributions. Across math and code, the average final overlap ratio and KL are $0.9759$ and $0.0036$ for domain-routed MOPD, $0.9173$ and $0.0346$ for the geometric mixture, and $0.8910$ and $0.0686$ for the arithmetic mixture. Domain routing yields a closer fit to the corresponding RL teacher in each domain than either mixture does. The close fit in both domains indicates that the student reaches a shared neighborhood of the two teachers (Figure~\ref{fig:motivation}(d)).

\Needspace{4\baselineskip}
Our contributions are as follows.
\begin{itemize}[topsep=2pt minus 0.5pt]
\interlinepenalty=10000
\item We analyze teacher reachability in single-teacher OPD through the student's statistical manifold. The same-pipeline RL teacher is on-manifold and reachable by construction. Larger same-family teachers typically lie off the manifold and are therefore unreachable.
\item We find that normalized geometric mixtures of the pre-RL and RL output distributions remain close to the student's manifold and are approximately reachable.
% We give a local bound on the departure of the e-geodesic between the pipeline's pre-RL and RL distributions from the student manifold at a given prefix, including a short extrapolation beyond the RL endpoint.
\item We find that in multi-teacher OPD, domain-routed distillation yields higher empirical reachability of each domain's RL teacher than unrouted distillation from mixtures of the same RL teachers' output distributions.
\end{itemize}

\section{Related Work}\label{sec:related}

\textbf{(i) OPD foundations.}
Knowledge distillation trains students to match teacher distributions~\citep{hinton2015}.
In off-policy sequence distillation, the student learns on teacher-generated prefixes but conditions on its own generations at inference, leading to exposure bias~\citep{gkd2023,states2025}.
OPD addresses this mismatch by querying the teacher on student-generated prefixes.
MiniLLM minimizes reverse KL, and GKD studies different divergence objectives on student rollouts~\citep{minillm2023,gkd2023}.
Sampled-token OPD uses the teacher--student log-probability difference on each sampled token as a training signal~\citep{tmlOPD2025}.
OPD can also transfer reasoning across modalities~\citep{vold2025,qwenaudio31_2026} and consolidate expertise across domains, reasoning effort levels, and training stages~\citep{mimov2_2026,deepseekv4_2026,kimik3_2026,glm5_2026}.

\textbf{(ii) Teacher target in OPD.}
OPD methods use two types of teacher targets. The first uses a teacher model's own output distribution at each prefix. Such methods can shape the training signal through trust regions, token-level corrections, or advantage weighting~\citep{tropd2026,r2opd2026,aopd2026}.
MOPD uses the designated specialist's distribution throughout each response~\citep{maMOPD2026}, and Latent-MOPD adds hidden-state supervision from the same specialist~\citep{latentMOPD2026}.
The second type constructs a target by combining or transforming outputs from multiple models.
TOP-D mixes teacher and student probabilities~\citep{topd2026}.
TrustMOPD weights each teacher's supervision by its estimated reliability at each prefix~\citep{trustmopd2026}.
W2S-OPD, $\Delta$-MOPD, and ExOPD-style methods use log-probability differences between checkpoints~\citep{w2sOPD2026,deltaMOPD2026,exopd2026,directOPD2026,opd2_2026,waypointOPD2026}.
RIDE extrapolates RL-induced changes in hidden representations~\citep{ride2026}.

\section{Preliminaries}\label{sec:prelim}

\subsection{On-Policy Distillation}\label{sec:prelim:opd}

Given a prompt $x\sim\mathcal{D}$, the student samples a rollout $y=(y_1,\dots,y_T)\sim\pth(\cdot\mid x)$ over vocabulary $\mathcal{V}$. OPD queries the teacher $\pT$ at the visited prefixes $s_t=(x,y_{<t})$ and minimizes the sequence-level objective
\begin{equation}
\mathcal{L}_{\mathrm{OPD}}(\theta)
= \E_x\,D_f\bigl(\pT(\cdot\mid x)\,\|\,\pth(\cdot\mid x)\bigr),
\label{eq:opd}
\end{equation}
where $D_f(P\|Q)=\E_Q[f(P/Q)]$ for a convex $f$ with $f(1)=0$~\citep{gkd2023,wen2023fdiv}. The choice $f(u)=-\log u$ gives the reverse KL.

Autoregressive factorization decomposes the reverse KL into a sum of expected per-token KL terms.
\begin{align}
\mathcal{L}_{\mathrm{OPD}}(\theta)
&= \E_{x,y}\,\log\frac{\pth(y\mid x)}{\pT(y\mid x)}\notag\\
&= \E_{x,y}\sum_{t=1}^{T}\log\frac{\pth(y_t\mid s_t)}{\pT(y_t\mid s_t)}\label{eq:decomp}\\
&= \E_{x,y}\!\sum_{t=1}^{T}\KL\!\bigl(\pth(\cdot\mid s_t)\|\pT(\cdot\mid s_t)\bigr).\notag
\end{align}

Full-vocabulary OPD computes each KL term over $\mathcal{V}$~\citep{gkd2023}. All our experiments use sampled-token OPD, which estimates the term from one token $y_t\sim\pth(\cdot\mid s_t)$ and uses the negated log-ratio as the advantage in a REINFORCE-style update~\citep{tmlOPD2025}:
\begin{equation}
A_t = \log\pT(y_t\mid s_t)-\log\pth(y_t\mid s_t).
\label{eq:sampled-advantage}
\end{equation}

\subsection{Statistical Manifold of LLMs}\label{sec:prelim:geom}

Fix a student architecture with parameter space $\Theta$. As the parameters $\theta$ vary over $\Theta$, the corresponding autoregressive policies $\pth$ trace out the family of policies that the architecture can represent. We call this family $\mathcal{M}$ the student's statistical manifold~\citep{amari2000}.
\begin{equation}
\mathcal{M}=\{\pth:\theta\in\Theta\}.
\label{eq:manifold}
\end{equation}
A single parameter setting $\theta$ specifies the next-token distribution at every prefix.

When the reverse-KL OPD objective attains its minimum, a minimizing policy $\pproj$ is a projection of the teacher policy onto $\mathcal M$:
\begin{equation}
\pproj\in\arg\min_{\pi\in\mathcal{M}}D_{\mathrm{KL}}\big(\pi\,\|\,\pT\big).
\label{eq:proj}
\end{equation}

\section{Experimental Setup}\label{sec:setup}

\subsection{Models}\label{sec:setup:models}

We use models from the Qwen3 family~\citep{qwen3_2025}.

\textbf{Single-teacher OPD (Section~\ref{sec:method:single}).} We initialize the student from pre-RL Qwen3-1.7B and distill separately from Qwen3-1.7B-RL, Qwen3-4B-RL, and Qwen3-8B-RL, all trained on math.

\textbf{Geometric mixture OPD (Section~\ref{sec:method:manifold}).} At each of 1.7B, 4B, and 8B, we initialize the student from the pre-RL model and use a normalized geometric mixture of the pre-RL and RL models' output distributions as the teacher. We test five mixture weights from $0.8$ to $1.2$.

\textbf{Multi-teacher OPD (Section~\ref{sec:mopd}).} We initialize the student from pre-RL Qwen3-4B and use its math and code RL counterparts as teachers. We run experiments with domain routing and with unrouted equal-weight geometric or arithmetic mixtures of the teacher distributions.

\subsection{Datasets}\label{sec:setup:data}

\textbf{Training data.} The math training set consists of 17,398 prompts from DAPO-Math-17k~\citep{dapo2025}. The code training set also contains 17,398 competition programming problems drawn from CodeContests~\citep{codecontests2022}, TACO~\citep{taco2023}, APPS~\citep{apps2021}, and Codeforces. Each code problem includes a natural-language statement and executable test cases.

\textbf{Test data.} We evaluate math performance on AIME 2025, AIME 2026, HMMT 2025, and HMMT 2026. For the multi-teacher experiments, we also evaluate code performance on LiveCodeBench v6~\citep{livecodebench2025}, HumanEval+, and MBPP+~\citep{evalplus2023}.

\subsection{Evaluation Protocol}\label{sec:exp:setup}

\textbf{Distributional fit.} At sampled prefixes of each student checkpoint's rollouts, we compare its next-token distribution $p_t$ with the reference distribution $q_t$. Let $S_t^{(p)}$ and $S_t^{(q)}$ be their sets of 16 most probable tokens. We average the top-16 overlap ratio and full-vocabulary KL divergence.
\begin{align}
\mathcal M_{\mathrm{overlap}}
  &= \E_t\!\left[\frac{|S_t^{(p)}\cap S_t^{(q)}|}{16}\right],
\label{eq:ov}\\
\mathcal M_{\mathrm{KL}}
  &= \E_t\!\left[\KL(p_t\|q_t)\right].
\label{eq:probe_kl}
\end{align}
The top-16 overlap ratio measures agreement on the most probable tokens~\citep{rethinkingOPD2026}. KL divergence measures discrepancies in token probabilities. A high overlap ratio and low KL indicate that the student and reference next-token distributions are close.

\textbf{Task evaluation.} All experiments use non-thinking mode for training and evaluation. We report avg@16 for math and avg@4 for code. The maximum generation length is 32,768 tokens, and the maximum sequence length is 40,960 tokens. Appendix~\ref{app:training} gives the detailed training and inference settings.

\section{Reachability of a Single Teacher}\label{sec:method:single}

We study reachability in single-teacher OPD by holding the pre-RL student fixed and varying the teacher. In each run, we use either the RL model from the same training pipeline or a larger model from the same family as the teacher. We track how closely the student matches each teacher during training and evaluate the resulting models on math benchmarks.

\begin{figure}[!t]
\centering
\includegraphics[width=\columnwidth]{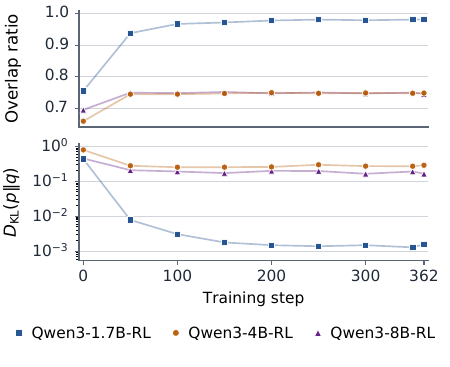}
\caption{Distributional fit of Qwen3-1.7B to the 1.7B-RL, 4B-RL, and 8B-RL teachers during OPD.}
\label{fig:offmanifold}
\end{figure}

\subsection{Fit to RL and Larger Same-Family Teachers}

For a same-pipeline RL teacher, the RL and pre-RL models share an architecture. From a statistical manifold perspective, the pre-RL model's manifold consists of the output distributions that this architecture can represent. The RL model's output distributions therefore lie on the same manifold. Setting the student model's parameters to those of the RL model reproduces the teacher's next-token distributions at every prefix, making the teacher reachable by construction.

For a larger same-family teacher, the teacher and student models differ in architecture. The teacher's output distributions may therefore lie off the student's statistical manifold, making the teacher unreachable. In that case, under the OPD objective, the student's output distributions can at best reach the projection of the teacher's output distributions onto the student's manifold (Eq.~\eqref{eq:proj}).

\subsection{Distributional Fit Results}\label{sec:exp:offmanifold}

\begin{table}[!t]
\centering
\footnotesize
\setlength{\tabcolsep}{2pt}
\caption{Accuracy (\%) on the four competition math benchmarks. Each RL teacher is followed by the Qwen3-1.7B student distilled from it.}
\label{tab:offacc}
\begin{tabular*}{\columnwidth}{@{}l@{\extracolsep{\fill}}cccc>{\columncolor{tabavg}}c@{}}
\toprule
 & \multicolumn{2}{c}{AIME} & \multicolumn{2}{c}{HMMT} &  \\
 & 2025 & 2026 & 2025 & 2026 & \multirow{-2}{*}{Avg.} \\
\midrule
Qwen3-1.7B & 10.00 & 10.62 & 3.75 & 7.20 & 7.89 \\
\midrule
Qwen3-1.7B-RL & 34.79 & 37.92 & 20.62 & 26.52 & 29.96 \\
\hspace{0.95em}$\to$ Distilled 1.7B & 35.21 & 37.08 & 20.42 & 26.52 & 29.81 \\
\midrule
Qwen3-4B-RL & 58.96 & 61.04 & 38.12 & 40.72 & 49.71 \\
\hspace{0.95em}$\to$ Distilled 1.7B & 35.00 & 37.71 & 21.46 & 27.46 & 30.41 \\
\midrule
Qwen3-8B-RL & 68.13 & 71.67 & 44.58 & 44.32 & 57.17 \\
\hspace{0.95em}$\to$ Distilled 1.7B & 38.12 & 43.75 & 26.46 & 25.57 & 33.47 \\
\bottomrule
\end{tabular*}
\end{table}

We run three OPD experiments, each starting from the same pre-RL Qwen3-1.7B model~\citep{qwen3_2025} and using a different RL teacher. We track overlap ratio and KL between the student and its teacher during training, following the evaluation protocol in Section~\ref{sec:exp:setup}.

Figure~\ref{fig:offmanifold} shows how distributional fit evolves during training. With the same-pipeline RL teacher, overlap ratio rises from $0.7548$ to $0.9379$ and KL falls from $0.4371$ to $0.0079$ in just 50 training steps. By the end of training, this run achieves the highest overlap ratio ($0.9816$) and the lowest KL ($0.0016$). For both larger same-family teachers, overlap ratio rises and KL falls in the first 50 training steps. Thereafter, overlap ratio stays near $0.75$ in both runs, and KL fluctuates around $0.27$ for Qwen3-4B-RL and $0.19$ for Qwen3-8B-RL.

The rapid improvement with the same-pipeline RL teacher shows that OPD can closely fit this on-manifold target despite the poor initial fit. The persistently weaker fit to the larger same-family teachers is consistent with their output distributions lying off the student's statistical manifold. For an off-manifold teacher, the gap between its output distributions and their projection onto the student's manifold (Eq.~\eqref{eq:proj}) limits empirical reachability.

\subsection{Task Performance}

Table~\ref{tab:offacc} compares each RL teacher with its distilled student on the four math benchmarks. The student distilled from the same-pipeline RL teacher nearly matches its teacher's average accuracy ($29.81\%$ vs. $29.96\%$). As teacher size increases to 4B and 8B, average teacher accuracy rises to $49.71\%$ and $57.17\%$, respectively. The corresponding 1.7B students reach only $30.41\%$ and $33.47\%$. Scaling up the teachers yields substantially higher benchmark accuracy, while the distilled Qwen3-1.7B students remain near $30\%$ average accuracy. This limited transfer illustrates the difficulty of matching a larger teacher's task performance through OPD and is consistent with the projection view in Eq.~\eqref{eq:proj}.

\takeaway{In OPD, the student can readily reach its same-pipeline RL teacher but has difficulty reaching larger same-family teachers.}

\section{Reachability of Geometric Mixture Teachers}\label{sec:method:manifold}

Combining model distributions in log space is a common method for constructing OPD targets~\citep{w2sOPD2026,deltaMOPD2026,exopd2026}. We study the reachability of geometric mixture teachers constructed from the pre-RL and RL output distributions of the same training pipeline. We analyze how these teachers relate to the student's statistical manifold, track how closely the student fits them during OPD, and evaluate the distilled models on math benchmarks.

% Leave the remaining space at the foot of the column.
\newpage
\subsection{Fit to Geometric Mixture Teachers}\label{sec:geom:fit}

At a fixed prefix $s_t$, let $\pS$ and $\pRL$ denote the pre-RL and RL next-token distributions. We define the geometric mixture teacher's distribution as
\begin{equation}
\begin{aligned}
g_\lambda(v) &= (1-\lambda)\log\pS(v)+\lambda\log\pRL(v), \\
\pL(v) &= \mathrm{softmax}(g_\lambda)(v) \\
       &= \frac{\pS(v)^{1-\lambda}\pRL(v)^\lambda}
               {\sum_{u\in\mathcal{V}}\pS(u)^{1-\lambda}\pRL(u)^\lambda}.
\end{aligned}
\label{eq:interp}
\end{equation}
Softmax normalizes over the vocabulary. Writing $Z_\lambda=\sum_{u\in\mathcal{V}}\exp(g_\lambda(u))$ for the denominator in Eq.~\eqref{eq:interp}, we obtain
\begin{equation}
\log\pL(v)=g_\lambda(v)-\log Z_\lambda.
\label{eq:loginterp}
\end{equation}

The mixture interpolates for $0<\lambda<1$ and mildly extrapolates for $\lambda>1$ close to $1$. On a statistical manifold, the exponential affine connection defines an e-geodesic~\citep{park2026softmax,amari2000}:
\begin{equation}
p^{\mathrm{e}}_\lambda=\mathrm{softmax}\bigl((1-\lambda)\log p_0+\lambda\log p_1\bigr),
\label{eq:egeodesic}
\end{equation}
where $p_0$ and $p_1$ are two distributions on the manifold.
Equation~\eqref{eq:interp} follows this path with $p_0=\pS$ and $p_1=\pRL$. The e-geodesic stays on the student's statistical manifold if it is e-flat~\citep{amari2000} and may leave the manifold otherwise.

\begin{figure}[!t]
\centering
\includegraphics[width=\columnwidth]{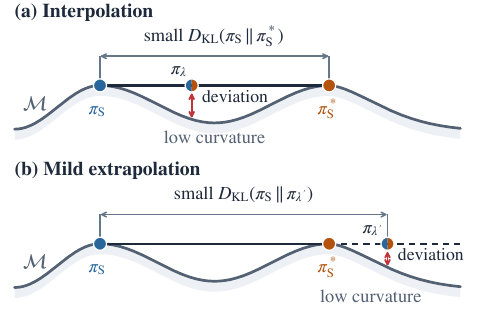}
\caption{Normalized geometric mixtures of the pre-RL and RL distributions remain close to the student's statistical manifold $\mathcal M$. A short chord and low local curvature keep the deviation small during interpolation (a) and mild extrapolation (b). $\pS$ and $\pRL$ denote the pre-RL and RL distributions, and $\pL$ and $\pi_{\lambda'}$ denote the interpolated and extrapolated teachers.}
\label{fig:chord}
\end{figure}

\begin{figure*}[!t]
\centering
\includegraphics[width=\linewidth]{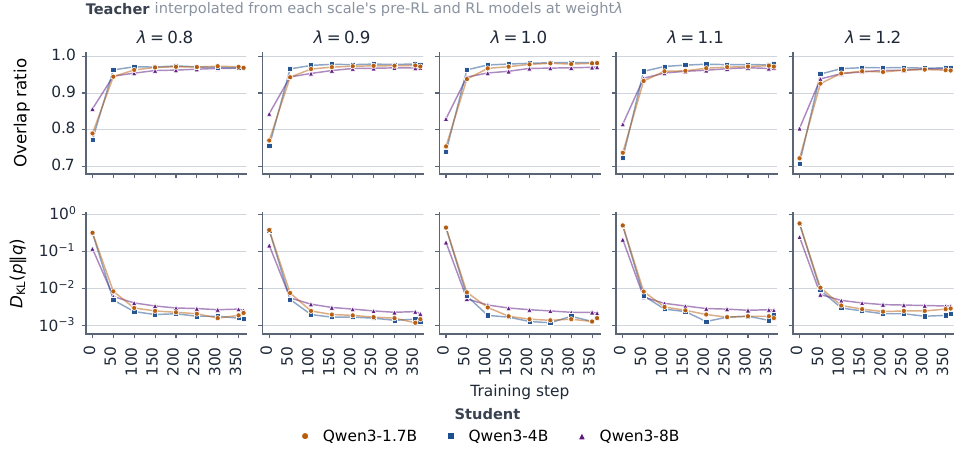}
\caption{Distributional fit to geometric mixture teachers during OPD training. Each column shows results for the 1.7B, 4B, and 8B students at one mixture weight $\lambda$.}
\label{fig:converge}
\end{figure*}

Geometrically, two properties keep the deviation from the student's manifold small (Figure~\ref{fig:chord}). First, the small KL divergence between the pre-RL and RL distributions gives a short chord, consistent with the modest parameter and distributional shifts reported during RL~\citep{mukherjee2025,zhu2025,sparse2026shifts}. The chord stays short under mild extrapolation. Second, we assume low local curvature along the chord, motivated by the gradual changes in token log-probabilities during RL~\citep{wang2026linear,sparse2026shifts}. A short chord and low local curvature keep the e-geodesic, and thus the geometric mixture, close to the student's manifold during interpolation and mild extrapolation. Appendix~\ref{app:geom} provides the detailed proof.

\subsection{Distributional Fit Results}\label{sec:exp:converge}

We evaluate how closely students fit geometric mixture teachers constructed from each pre-RL model and its math RL counterpart. For each of the 1.7B, 4B, and 8B models, we run OPD with five mixture weights from $0.8$ to $1.2$. We initialize each student from its pre-RL model and use the same OPD configuration as in the single-teacher experiments.

Intuitively, the pre-RL and RL distributions used here are close to each other, so $Z_\lambda$ is close to one and $\log Z_\lambda$ is close to zero. Appendix~\ref{app:ct} gives an upper bound on $|\log Z_\lambda|$ in terms of the KL divergence between the endpoints. In our experiments, $|\log Z_\lambda|$ is about two orders of magnitude smaller than $|g_\lambda(y_t)|$. During training, we therefore omit $\log Z_\lambda$ and use $g_\lambda(y_t)-\log\pth(y_t\mid s_t)$ as the sampled-token advantage (Eq.~\eqref{eq:sampled-advantage}). We compute overlap ratio and KL against the normalized teacher distribution in Eq.~\eqref{eq:interp}.

Figure~\ref{fig:converge} shows that the trained students closely match their respective normalized geometric mixture teachers. At all three model scales and for all five mixture weights from $0.8$ to $1.2$, overlap ratio rises sharply and KL falls rapidly in the first 50 training steps. By the end of training, overlap ratio ranges from $0.9612$ to $0.9829$ and KL from $0.0013$ to $0.0034$. The close final fit supports the approximate reachability of normalized geometric mixture teachers.

\subsection{Task Performance}\label{sec:exp:main}

\begin{table}[!t]
\centering
\footnotesize
\setlength{\tabcolsep}{2pt}
\caption{Accuracy (\%) on the four competition math benchmarks at three model scales. OPD rows show results for students distilled from geometric mixture teachers at the indicated weights.}
\label{tab:main}
\begin{tabular*}{\columnwidth}{@{\extracolsep{\fill}}lccccc}
\toprule
 & \multicolumn{2}{c}{AIME} & \multicolumn{2}{c}{HMMT} & \cellcolor{tabavg} \\
 & 2025 & 2026 & 2025 & 2026 & \cellcolor{tabavg}\multirow{-2}{*}{Avg.} \\
\midrule
Qwen3-1.7B & 10.00 & 10.62 & 3.75 & 7.20 & \cellcolor{tabavg}7.89 \\
Qwen3-1.7B-RL & 34.79 & 37.92 & 20.62 & 26.52 & \cellcolor{tabavg}29.96 \\
OPD ($\lambda=0.8$) & 32.08 & 32.92 & 20.83 & 24.62 & \cellcolor{tabavg}27.61 \\
OPD ($\lambda=0.9$) & 35.00 & 38.33 & 21.25 & 27.08 & \cellcolor{tabavg}30.42 \\
OPD ($\lambda=1.0$) & 34.17 & 35.42 & 19.58 & 28.22 & \cellcolor{tabavg}29.35 \\
OPD ($\lambda=1.1$) & 35.42 & 35.42 & 21.88 & \textbf{29.55} & \cellcolor{tabavg}30.57 \\
OPD ($\lambda=1.2$) & \textbf{36.04} & \textbf{38.75} & \textbf{23.13} & 27.65 & \cellcolor{tabavg}\textbf{31.39} \\
\midrule
Qwen3-4B & 18.75 & 17.08 & 11.67 & 16.86 & \cellcolor{tabavg}16.09 \\
Qwen3-4B-RL & 58.96 & 61.04 & 38.12 & 40.72 & \cellcolor{tabavg}49.71 \\
OPD ($\lambda=0.8$) & 56.25 & 58.33 & 36.67 & 39.39 & \cellcolor{tabavg}47.66 \\
OPD ($\lambda=0.9$) & 60.00 & 59.17 & 35.83 & 40.53 & \cellcolor{tabavg}48.88 \\
OPD ($\lambda=1.0$) & 58.33 & \textbf{62.08} & 39.58 & 39.77 & \cellcolor{tabavg}49.94 \\
OPD ($\lambda=1.1$) & 61.25 & 58.96 & 41.04 & 40.15 & \cellcolor{tabavg}50.35 \\
OPD ($\lambda=1.2$) & \textbf{61.88} & 61.88 & \textbf{41.25} & \textbf{41.29} & \cellcolor{tabavg}\textbf{51.58} \\
\midrule
Qwen3-8B & 19.17 & 16.04 & 11.87 & 18.94 & \cellcolor{tabavg}16.51 \\
Qwen3-8B-RL & 68.13 & 71.67 & 44.58 & 44.32 & \cellcolor{tabavg}57.18 \\
OPD ($\lambda=0.8$) & 67.08 & 66.67 & 43.13 & 43.75 & \cellcolor{tabavg}55.16 \\
OPD ($\lambda=0.9$) & 68.33 & 69.79 & 42.50 & 45.08 & \cellcolor{tabavg}56.43 \\
OPD ($\lambda=1.0$) & 70.21 & 72.08 & 44.58 & 44.51 & \cellcolor{tabavg}57.85 \\
OPD ($\lambda=1.1$) & \textbf{70.42} & 70.63 & 46.67 & 43.37 & \cellcolor{tabavg}57.77 \\
OPD ($\lambda=1.2$) & 69.37 & \textbf{72.50} & \textbf{48.96} & \textbf{45.27} & \cellcolor{tabavg}\textbf{59.03} \\
\bottomrule
\end{tabular*}
\end{table}

Table~\ref{tab:main} reports accuracy on the four math benchmarks for the pre-RL models, the RL models, and the students distilled from normalized geometric mixture teachers. In the sweep from $\lambda=0.8$ to $1.2$, average accuracy peaks at $\lambda=1.2$ for all three model scales. Interpolation at $\lambda=0.8$ and $0.9$ yields no consistent gains across model scales. At $\lambda=1.2$, the distilled students improve average accuracy by $1.2$--$2.0\%$ over the students distilled from the RL teacher ($\lambda=1$) and by $1.4$--$1.9\%$ over the corresponding RL models. We further compare the math accuracy of the geometric mixture teachers at $\lambda=1.2$ under direct decoding with that of their distilled students (Table~\ref{tab:converge}). At all three model scales, the distilled students match the teachers' math performance and achieve slightly higher average accuracy. These results support the approximate reachability of the geometric mixture teachers.

\begin{table}[!t]
\centering
\footnotesize
\setlength{\tabcolsep}{2pt}
\caption{Math benchmark accuracy (\%) for the RL models, the normalized geometric mixture teachers at $\lambda=1.2$ (direct decoding), and corresponding distilled students.}
\label{tab:converge}
\begin{tabular*}{\columnwidth}{@{\extracolsep{\fill}}lccccc}
\toprule
 & \multicolumn{2}{c}{AIME} & \multicolumn{2}{c}{HMMT} & \cellcolor{tabavg} \\
 & 2025 & 2026 & 2025 & 2026 & \cellcolor{tabavg}\multirow{-2}{*}{Avg.} \\
\midrule
Qwen3-1.7B-RL & 34.79 & 37.92 & 20.62 & 26.52 & \cellcolor{tabavg}29.96 \\
Mixture teacher & 35.21 & \textbf{39.79} & 21.25 & \textbf{28.03} & \cellcolor{tabavg}31.02 \\
\hspace{0.7em}$\to$ Distilled 1.7B & \textbf{36.04} & 38.75 & \textbf{23.13} & 27.65 & \cellcolor{tabavg}\textbf{31.39} \\
\midrule
Qwen3-4B-RL & 58.96 & 61.04 & 38.12 & 40.72 & \cellcolor{tabavg}49.71 \\
Mixture teacher & \textbf{61.88} & 61.25 & 40.21 & 40.34 & \cellcolor{tabavg}50.92 \\
\hspace{0.7em}$\to$ Distilled 4B & \textbf{61.88} & \textbf{61.88} & \textbf{41.25} & \textbf{41.29} & \cellcolor{tabavg}\textbf{51.58} \\
\midrule
Qwen3-8B-RL & 68.13 & 71.67 & 44.58 & 44.32 & \cellcolor{tabavg}57.18 \\
Mixture teacher & 66.04 & 71.67 & 47.50 & 42.80 & \cellcolor{tabavg}57.00 \\
\hspace{0.7em}$\to$ Distilled 8B & \textbf{69.37} & \textbf{72.50} & \textbf{48.96} & \textbf{45.27} & \cellcolor{tabavg}\textbf{59.03} \\
\bottomrule
\end{tabular*}
\end{table}

\takeaway{In OPD, the student can closely fit geometric mixture teachers constructed from the pre-RL and RL distributions, including mild extrapolations beyond the RL model.}

\FloatBarrier

\section{Reachability of Multiple Teachers}\label{sec:mopd}

We analyze teacher reachability in multi-teacher OPD. We compare MOPD~\citep{maMOPD2026} and ExOPD~\citep{exopd2026} with two unrouted equal-weight mixtures of the teacher distributions, one geometric (GeoMix) and one in probability space (ProbMix). We measure distributional fit during training and evaluate the distilled students on math and code benchmarks.

\begin{table*}[!t]
\begin{minipage}[t]{\columnwidth}
\centering
\footnotesize
\setlength{\tabcolsep}{2pt}
\caption{Math benchmark accuracy (\%) for the math RL teacher and distilled students.}
\label{tab:mopd:math}
\begin{tabular*}{\columnwidth}{@{\extracolsep{\fill}}lccccc}
\toprule
 & \multicolumn{2}{c}{AIME} & \multicolumn{2}{c}{HMMT} & \cellcolor{tabavg} \\
\multirow{-2}{*}{Variant} & 2025 & 2026 & 2025 & 2026 & \cellcolor{tabavg}\multirow{-2}{*}{Avg.} \\
\midrule
Math RL & 58.96 & \textbf{61.04} & 38.12 & 40.72 & \cellcolor{tabavg}49.71 \\
\midrule
MOPD & 55.83 & 59.79 & \textbf{40.21} & 39.39 & \cellcolor{tabavg}48.81 \\
ExOPD & \textbf{59.17} & 60.83 & 38.12 & \textbf{41.67} & \cellcolor{tabavg}\textbf{49.95} \\
GeoMix & 58.33 & 59.79 & 34.79 & 37.12 & \cellcolor{tabavg}47.51 \\
ProbMix & 50.21 & 54.37 & 28.96 & 33.33 & \cellcolor{tabavg}41.72 \\
\bottomrule
\end{tabular*}
\end{minipage}%
\hfill
\begin{minipage}[t]{\columnwidth}
\centering
\footnotesize
\setlength{\tabcolsep}{2pt}
\caption{Code benchmark accuracy (\%) for the code RL teacher and distilled students.}
\label{tab:mopd:code}
\begin{tabular*}{\columnwidth}{@{\extracolsep{\fill}}lcccc}
\toprule
Variant & LCB v6 & HumanEval+ & MBPP+ & \cellcolor{tabavg}Avg. \\
\midrule
Code RL & 34.14 & 82.01 & 60.05 & \cellcolor{tabavg}58.73 \\
\midrule
MOPD & 38.71 & 81.25 & 64.15 & \cellcolor{tabavg}61.37 \\
ExOPD & 38.43 & \textbf{82.32} & 64.75 & \cellcolor{tabavg}61.83 \\
GeoMix & \textbf{40.71} & 80.49 & \textbf{65.34} & \cellcolor{tabavg}\textbf{62.18} \\
ProbMix & \textbf{40.71} & 81.71 & 63.16 & \cellcolor{tabavg}61.86 \\
\bottomrule
\end{tabular*}
\end{minipage}%
\end{table*}

\subsection{Fit to Multi-Teacher Targets}\label{sec:mopd:targets}

Let $d(x)$ denote the domain of prompt $x$, either math or code. We denote the output distributions of the RL teacher for domain $d$, the pre-RL model, and the student by $\pi_{d}$, $\pS$, and $\pth$, respectively. In the advantage formulas below, each distribution is evaluated at the sampled token $y_t$.

\textbf{MOPD.} Following MOPD~\citep{maMOPD2026}, we route each prompt to its domain teacher and use $\pi_{d(x)}$ as the target in Eq.~\eqref{eq:sampled-advantage}.

Under MOPD, each RL teacher's output distributions lie on the student's statistical manifold, so each teacher is individually reachable. With the corresponding teacher as the target in each domain, training moves the student's output distributions along the manifold toward a shared neighborhood of the two teachers.

\textbf{ExOPD.} We apply ExOPD~\citep{exopd2026} to the selected domain teacher. We use Eq.~\eqref{eq:interp} with $\lambda=1.2$ and endpoints $\pS$ and $\pi_{d(x)}$. Omitting the log-normalizer gives the sampled-token advantage
\begin{equation}
A_t=1.2\log\pi_{d(x)}-0.2\log\pS-\log\pth.
\label{eq:routed-exopd-advantage}
\end{equation}

By the analysis in Section~\ref{sec:geom:fit}, the mildly extrapolated distributions remain approximately on the student's manifold. Training moves the student's output distributions along the manifold toward a shared neighborhood of the two extrapolated targets.

\textbf{GeoMix.} Without domain routing, we use an equal-weight geometric mixture of the two teacher distributions and omit its log-normalizer in the sampled-token advantage.
\begin{equation}
A_t=0.5\log\pi_{\mathrm{math}}+0.5\log\pi_{\mathrm{code}}-\log\pth.
\label{eq:logmix-advantage}
\end{equation}

\textbf{ProbMix.} Without domain routing, we use an equal-weight arithmetic mixture of the two teacher distributions as the target. We compute the sampled-token advantage as the difference between the mixture and student log-probabilities.
\begin{equation}
A_t=\log\bigl(0.5\pi_{\mathrm{math}}+0.5\pi_{\mathrm{code}}\bigr)-\log\pth.
\label{eq:probmix-advantage}
\end{equation}

Mixing the two RL teachers' on-manifold output distributions may yield a target off the student's manifold. In our experiments, the student distilled with MOPD fits the corresponding RL teacher more closely in both math and code than the students distilled from the unrouted mixtures do.

\begin{figure}[!t]
\centering
\includegraphics[width=\columnwidth]{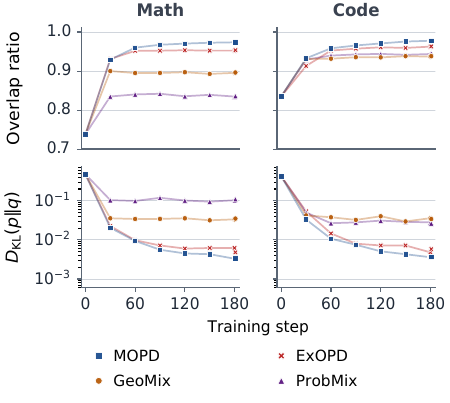}
\caption{Distributional fit of Qwen3-4B during multi-teacher OPD with MOPD~\citep{maMOPD2026}, ExOPD~\citep{exopd2026}, GeoMix, and ProbMix.}
\label{fig:mopd}
\end{figure}

\subsection{Distributional Fit Results}\label{sec:mopd:evaluation}

We initialize each student from the same pre-RL Qwen3-4B model. In all four multi-teacher runs, we track overlap ratio and KL between the student and the corresponding RL teacher in each domain.

Figure~\ref{fig:mopd} shows that MOPD improves sharply in the first 30 steps. Across math and code, the average final overlap ratio and KL are $0.9759$ and $0.0036$ for MOPD, $0.9173$ and $0.0346$ for GeoMix, and $0.8910$ and $0.0686$ for ProbMix. MOPD brings the student closer to the original RL teacher in each domain than either unrouted mixture does.

ExOPD yields slightly lower overlap ratio and higher KL than MOPD in both domains. Its mean final overlap ratio and KL across math and code are $0.9584$ and $0.0053$, respectively. The close fit in both domains indicates that MOPD and ExOPD both bring the student into a shared neighborhood of the two original RL teachers.

\subsection{Task Performance}\label{sec:mopd:performance}

Tables~\ref{tab:mopd:math} and~\ref{tab:mopd:code} report math and code benchmark accuracy, respectively. MOPD averages $54.19\%$ across the seven benchmarks, close to the $53.58\%$ obtained by averaging the math RL teacher's four math benchmark scores and the code RL teacher's three code benchmark scores. ExOPD improves on MOPD in both domains and reaches $55.04\%$ overall. GeoMix achieves a comparable overall average of $53.80\%$, with higher code and lower math accuracy than MOPD. ProbMix slightly exceeds MOPD on code and trails it substantially on math ($41.72\%$ vs. $48.81\%$). These results show that MOPD and ExOPD effectively integrate the capabilities of multiple teachers, that GeoMix delivers less consistent performance across domains, and that ProbMix is less effective at capability integration overall.

\takeaway{In multi-teacher OPD, domain-routed distillation yields a closer fit to each domain's RL teacher than unrouted distillation from mixtures of the same RL teachers' output distributions.}

\Needspace{6\baselineskip}
\section{Conclusion}\label{sec:conclusion}

We study teacher reachability in on-policy distillation through the statistical manifold of the student. A same-architecture RL teacher is reachable by construction, and the student fits it closely in training. The larger same-family teachers we test are harder to fit. Normalized geometric mixtures of pre-RL and RL output distributions remain close to the student's manifold, and the trained students closely fit these targets in our experiments. In multi-teacher OPD, domain routing yields a closer fit to each original RL teacher than unrouted mixing. Both MOPD and ExOPD bring the student into a shared neighborhood of the original RL teachers. These findings motivate using teacher reachability to guide the selection, construction, and routing of OPD distillation targets.

\clearpage
\section*{Limitations}
\addcontentsline{toc}{section}{Limitations}

Given our computational budget, we evaluate only the Qwen3 model family, with student models ranging from 1.7B to 8B parameters. Whether the observed patterns of teacher reachability generalize to other model families and larger models remains an open question.

\section*{Ethics Statement}
\addcontentsline{toc}{section}{Ethics Statement}

This study uses publicly available Qwen3 base model checkpoints and datasets. The analysis relies on model-generated rollouts, and task performance is evaluated using existing public benchmarks. We did not recruit human participants or collect new personal data for this study.

\bibliographystyle{plainnat}

\clearpage
\appendix

\makeatletter
\setlength{\@fptop}{0pt}
\makeatother

\section*{Appendix}
\addcontentsline{toc}{section}{Appendix}
\setcounter{section}{0}
\renewcommand{\thesubsection}{\Alph{subsection}}

\subsection{Training and Evaluation Details}\label{app:training}

Table~\ref{tab:hyper} covers single-teacher OPD, geometric mixture OPD, and math RL, all on the 17,398 prompts in DAPO-Math-17k~\citep{dapo2025}. Table~\ref{tab:mopd_hyper} gives the training configuration for multi-teacher OPD on the combined math and code training sets (Section~\ref{sec:setup:data}). All multi-teacher runs use the step-543 math and code RL teachers.

\textbf{Inference settings.} Distributional probes use temperature 1.0, top-$k=20$, top-$p=1.0$, and seed 42, with separate limits of 8,192 tokens for generation and for the prefix. For task benchmarks, we use non-thinking mode, temperature 0.7, top-$p=0.95$, and no top-$k$ cutoff. The maximum completion and sequence lengths are 32,768 and 40,960 tokens, respectively. We sample 16 completions per math problem and 4 per code problem.

\begin{table}[!htbp]
\centering
\footnotesize
\caption{Hyperparameters for single-teacher OPD, geometric mixture OPD, and math RL.}
\label{tab:hyper}
\setlength{\tabcolsep}{2pt}
\begin{tabular*}{\columnwidth}{@{\extracolsep{\fill}}lll@{}}
\toprule
Hyperparameter & OPD & Math RL \\
\midrule
Epochs / steps & 1 / 362 & 1 / 543 \\
Global batch size & 48 & 256 ($32\times 8$) \\
RL group size & --- & 8 \\
\midrule
\multicolumn{3}{@{}l}{\textit{Shared settings}} \\
Training data & \multicolumn{2}{l@{}}{DAPO-Math-17k} \\
Optimizer & \multicolumn{2}{l@{}}{AdamW} \\
Learning rate & \multicolumn{2}{l@{}}{$10^{-6}$ (constant)} \\
Weight decay & \multicolumn{2}{l@{}}{0.1} \\
Gradient clipping & \multicolumn{2}{l@{}}{1.0} \\
Rollout temperature & \multicolumn{2}{l@{}}{1.0} \\
Rollout top-$k$ / top-$p$ & \multicolumn{2}{l@{}}{20 / 1.0} \\
Max completion length & \multicolumn{2}{l@{}}{10,240} \\
Max sequence length & \multicolumn{2}{l@{}}{12,288} \\
Seed & \multicolumn{2}{l@{}}{42} \\
\bottomrule
\end{tabular*}
\end{table}

\begin{table}[!htbp]
\centering
\footnotesize
\setlength{\tabcolsep}{1.5pt}
\caption{Training configuration for multi-teacher OPD.}
\label{tab:mopd_hyper}
\begin{tabular}{@{}ll@{}}
\toprule
Hyperparameter & Value \\
\midrule
Training data & Math and code (17,398 each) \\
Epochs / final step & 1 / 181 \\
Global batch size & 192 \\
Rollouts per prompt & 1 \\
Optimizer & Adam \\
$(\beta_1,\beta_2,\epsilon)$ & $(0.9,0.95,10^{-8})$ \\
Learning rate & $10^{-6}$ (constant) \\
Warmup steps & 0 \\
Weight decay / clipping & 0.1 / 1.0 \\
Rollout temperature & 1.0 \\
Rollout top-$k$ / top-$p$ & 20 / 1.0 \\
Max completion length & 10,240 \\
Max sequence length & 12,288 \\
Data shuffling seed & 42 \\
\bottomrule
\end{tabular}
\end{table}

\subsection{The Deviation Is Bounded by the Endpoint KL}\label{app:geom}

Fix a prefix $s_t$. Write $p_0=\pS(\cdot\mid s_t)$ and $p_1=\pRL(\cdot\mid s_t)$ for the endpoints, and $p_u=p_u^{\mathrm e}$ for their geometric mixture at weight $u$ (Eq.~\eqref{eq:egeodesic}). We measure the Euclidean distance from $p_u$ to the fixed-prefix student family $\mathcal M=\{\pth(\cdot\mid s_t):\theta\in\Theta\}$. To find a nearby distribution in $\mathcal M$, we project the chord $c(u)=p_0+u(p_1-p_0)$ onto the manifold (Figure~\ref{fig:chord}).

Fix $\Lambda\ge 1$. Assume that the endpoints lie on a regular patch of $\mathcal M$ and that $c([0,\Lambda])$ lies in a tubular neighborhood of this patch. Let $\Pi$ be the Euclidean nearest-point projection onto the patch. Assume that $\Pi$ is $C^2$ there with $\|\mathrm d^2\Pi\|_{\mathrm{op}}\le B$. Write $p_{\min}>0$ for a common lower bound on all token probabilities along the mixture path $p_u$ for $0\le u\le\Lambda$.

\begin{proposition}\label{prop:departure}
Let $K=\KL(p_0\|p_1)$ and $C=B+2/p_{\min}^2$. For every $\lambda\in[0,\Lambda]$,
\begin{equation}
 \mathrm{dist}(p_\lambda,\mathcal M)
 \le C\,\lambda|1-\lambda|K .
\label{eq:departure}
\end{equation}
\end{proposition}

\begin{proof}
Set $q_u=\Pi(c(u))$. The error $F(u)=p_u-q_u$ vanishes at $u=0$ and $u=1$, where both curves pass through the endpoints. For any such twice continuously differentiable $F$, the linear interpolation remainder gives
\begin{equation}
 \|F(\lambda)\|_2 \le
 \frac{\lambda|1-\lambda|}{2}\sup_{u\in I_\lambda}\|F''(u)\|_2,
\label{eq:endpoint-remainder}
\end{equation}
where $I_\lambda=[0,\max\{1,\lambda\}]$ for $\lambda\ge 0$. This follows by applying the scalar remainder formula to $\langle a,F\rangle$ for each unit vector $a$ and taking the supremum. For $\lambda>1$, the remainder uses derivatives up to $\lambda$, so the estimate also covers extrapolation.

We bound the second derivatives of the two curves separately. Write $r=p_1-p_0$ and $\varepsilon=\|r\|_2$. The chord has constant velocity $r$, so $q_u''=\mathrm d^2\Pi_{c(u)}[r,r]$ and $\|q_u''\|_2\le B\varepsilon^2$. For the mixture curve, set $\delta(v)=\log(p_1(v)/p_0(v))$ and write $\mu_u$ and $\sigma_u^2$ for its mean and variance under $p_u$. Differentiating the normalized weights $p_u(v)\propto p_0(v)e^{u\delta(v)}$ gives
\[
\begin{aligned}
 p_u'(v) &= p_u(v)(\delta(v)-\mu_u),\\
 p_u''(v) &= p_u(v)\big[(\delta(v)-\mu_u)^2-\sigma_u^2\big],
\end{aligned}
\]
since $\mu_u'=\sigma_u^2$. Summing absolute values in the second identity gives $\|p_u''\|_2\le\|p_u''\|_1\le 2\sigma_u^2\le 2\|\delta\|_\infty^2$.

The logarithm is $1/p_{\min}$-Lipschitz on $[p_{\min},1]$, and Pinsker's inequality gives $\varepsilon\le\|r\|_1\le\sqrt{2K}$. Thus
\begin{equation}
 \|\delta\|_\infty\le\frac{\varepsilon}{p_{\min}}
 \le\frac{\sqrt{2K}}{p_{\min}} .
\label{eq:endpoint-logratio}
\end{equation}
Combining the two derivative bounds yields $\|F''(u)\|_2\le C\varepsilon^2\le 2CK$. Equation~\eqref{eq:endpoint-remainder} now bounds $\|p_\lambda-q_\lambda\|_2$. Since $q_\lambda\in\mathcal M$, the same bound holds for the distance to $\mathcal M$.
\end{proof}

The factor $\lambda|1-\lambda|$ vanishes at both endpoints. It reaches $1/4$ midway between them and grows as $\lambda(\lambda-1)$ past the RL endpoint. For the student-to-teacher KL used in OPD, $\log x\le x-1$ and $p_\lambda(v)\ge p_{\min}$ give
\begin{equation}
 \KL(q_\lambda\|p_\lambda)
 \le \|q_\lambda-p_\lambda\|_2^2/p_{\min}.
\label{eq:projection-kl}
\end{equation}
The best achievable KL at this prefix is therefore $O(K^2)$ for fixed $B$, $p_{\min}$, and $\Lambda$. The parameters realizing $q_\lambda$ may vary across prefixes. Figure~\ref{fig:converge} measures the fit across prefixes for a single trained checkpoint at each scale and weight.

\subsection{The Log-Normalizer of the Geometric Mixture}\label{app:ct}

At the same fixed prefix, let $\delta(v)=\log(p_1(v)/p_0(v))$. The log-normalizer in Eq.~\eqref{eq:interp} is
\begin{equation}
 c_t(u)=\log Z_u=\log\E_{p_0}\big[e^{u\delta}\big].
\label{eq:ctexpectation}
\end{equation}
Here we need only the endpoint probability bound $p_0(v),p_1(v)\ge p_{\min}>0$. Since $\E_{p_0}[e^\delta]=1$, the log-normalizer vanishes at both $u=0$ and $u=1$.

\begin{proposition}\label{prop:ct}
For $K=\KL(p_0\|p_1)$ and any $\lambda\ge 0$,
\begin{equation}
 |c_t(\lambda)|\le \frac{\lambda|1-\lambda|}{p_{\min}^2}\,K .
\label{eq:ctbound}
\end{equation}
For fixed $p_{\min}$ and bounded $\lambda$, the following expansion holds uniformly as $K\to0$.
\begin{equation}
 c_t(\lambda)=\lambda(\lambda-1)K+O(K^{3/2}).
\label{eq:ctleading}
\end{equation}
\end{proposition}

\begin{proof}
Differentiating $\log Z_u$ gives $c_t'(u)=\E_{p_u}[\delta]$ and $c_t''(u)=\operatorname{Var}_{p_u}(\delta)$. The variance is at most $\|\delta\|_\infty^2\le 2K/p_{\min}^2$ by Eq.~\eqref{eq:endpoint-logratio}. Applying the two-endpoint bound in Eq.~\eqref{eq:endpoint-remainder} to $c_t$ gives Eq.~\eqref{eq:ctbound}.

For the expansion, $c_t'(0)=\E_{p_0}[\delta]=-K$. The third derivative is the third central moment of $\delta$ under $p_u$, so $|c_t'''(u)|\le 8\|\delta\|_\infty^3=O(K^{3/2})$ uniformly in $u$. Taylor expansion at zero therefore gives, for bounded $u$,
\[
 c_t(u)=-uK+\tfrac12 u^2 c_t''(0)+O(K^{3/2}).
\]
Setting $u=1$ and using $c_t(1)=0$ gives $c_t''(0)=2K+O(K^{3/2})$. Substituting this value at $u=\lambda$ gives Eq.~\eqref{eq:ctleading}.
\end{proof}

\paragraph{Sign of the log-normalizer.}
On $[0,1]$, convexity places $c_t$ above its tangent at zero and below the chord through its endpoints. Hence
\begin{equation}
 -\lambda K\le c_t(\lambda)\le 0
 \qquad (0\le\lambda\le1).
\label{eq:cttwosided}
\end{equation}
When $p_0\ne p_1$, the variance of $\delta$ is positive, so both inequalities are strict in the interior. Outside $[0,1]$, the endpoint tangents give $c_t(\lambda)\ge-\lambda K>0$ for $\lambda<0$ and $c_t(\lambda)\ge(\lambda-1)\KL(p_1\|p_0)>0$ for $\lambda>1$.

\paragraph{Sharpness of the remainder.}
Take $p_0=(3/4,1/4)$ and $p_1=(3/4+\epsilon,1/4-\epsilon)$. Expanding the two terms of $Z_\lambda$ and the endpoint KL in $\epsilon$ gives $K=\tfrac83\epsilon^2+O(\epsilon^3)$ and
\[
\begin{aligned}
 c_t(\lambda)-\lambda(\lambda-1)K
 &=\tfrac{64}{27}\lambda^2(1-\lambda)\epsilon^3\\
 &\quad+O(\epsilon^4).
\end{aligned}
\]
For any fixed $\lambda\notin\{0,1\}$, the cubic coefficient is nonzero. The error in Eq.~\eqref{eq:ctleading} thus has order $K^{3/2}$ for this family.

\end{document}